\documentclass[letterpaper]{article} % DO NOT CHANGE THIS
\usepackage{aaai2027}  % DO NOT CHANGE THIS
\usepackage[hyphens]{url}  % DO NOT CHANGE THIS
\usepackage{graphicx} % DO NOT CHANGE THIS
\usepackage{natbib}  % DO NOT CHANGE THIS AND DO NOT ADD ANY OPTIONS TO IT
\usepackage{caption} % DO NOT CHANGE THIS AND DO NOT ADD ANY OPTIONS TO IT
\usepackage{algorithm}
\usepackage{algorithmic}
\usepackage{multirow}
\usepackage{adjustbox}
\usepackage[table]{xcolor}
\usepackage{makecell}
\usepackage{bm}
\usepackage{amsmath}
\usepackage{pifont}
\newcommand{\cmark}{\ding{51}}
\newcommand{\xmark}{\ding{55}}

\usepackage{newfloat}
\usepackage{listings}
\DeclareCaptionStyle{ruled}{labelfont=normalfont,labelsep=colon,strut=off} % DO NOT CHANGE THIS
\floatstyle{ruled}
\newfloat{listing}{tb}{lst}{}
\floatname{listing}{Listing}

\usepackage{booktabs}

\title{SDVIFusion: Visible-Only Infrared-Visible Image Fusion for Scalable Downstream Tasks}
\author{
    Meng Ma\textsuperscript{\rm 1},
    Yafei Zhang\textsuperscript{\rm 1},
    Huafeng Li\textsuperscript{\rm 1},
    Wen Wang\textsuperscript{\rm 2},
    Pu Li\textsuperscript{\rm 1},
    Minghong Xie\textsuperscript{\rm 1}\corresponding
}
\affiliations{
    \textsuperscript{\rm 1}School of Information Engineering and Automation, Kunming University of Science and Technology, Kunming, China\\
    \textsuperscript{\rm 2}School of Mathematics and Statistics, Yunnan University, Kunming, China\\
    haruki\_ma@163.com, zyfeimail@163.com, hfchina99@163.com, sophia\_84@126.com, lip@stu.kust.edu.cn, minghongxie@163.com
}

\begin{document}
\maketitle

\begin{abstract}
	Infrared-visible image fusion is crucial for various visual perception tasks. However, in real-world scenarios, the infrared modality is often missing or unstable due to sensor cost, device limitations. Existing missing-infrared fusion methods usually suffer from distorted fusion results, high parameter costs, and limited adaptability to scalable downstream tasks. To address these issues, this paper proposes \textbf{SDVIFusion}, a lightweight infrared-visible image fusion method designed for missing infrared modality and scalable downstream task adaptation. Specifically, without real infrared inputs, SDVIFusion constructs a semantic relation graph from the visible image and uses a semantic-guided GNN to infer region-aware pseudo-infrared features, which are fused with visible features to generate the base fused image. Subsequently, based on the frozen base fusion decoder, we introduce a continual fusion adaptation mechanism for scalable downstream tasks. It learns shared features and task-specific offset vectors to generate residuals for different tasks, enabling continual adaptation without modifying the fusion backbone while maintaining stable performance with negligible memory growth. Experimental results show that SDVIFusion can generate fused images with infrared perception capability using only visible inputs, and can flexibly adapt to continuously increasing downstream tasks.
\end{abstract}

\begin{links}
	\link{Code}{https://github.com/harukiv/SDVIFusion}
\end{links}

\section{Introduction}

Infrared-visible image fusion integrate the complementary features from two modalities to generate a more informative image. Existing fusion methods generally rely on the prerequisite of paired infrared and visible images. 
However, in real-world scenarios, visible images are much easier to acquire than their infrared counterparts. Thus, it is of great interest to explore how the benefits of infrared-visible fusion can be retained with visible images alone. Recently, MagicFuse~\cite{2} mines structural information from the visible spectrum and employs diffusion models to achieve single visible image fusion. DCMIF~\cite{1} leverages a dictionary in a unified bimodal coefficient space to infer pseudo-infrared features and achieve fusion from a single visible image. Although these methods enable infrared-visible fusion with missing infrared modality, they still suffer from unsatisfactory fusion quality and relatively high model complexity. 

\begin{figure}[t]
	\centering
	\includegraphics[width=0.95\columnwidth]{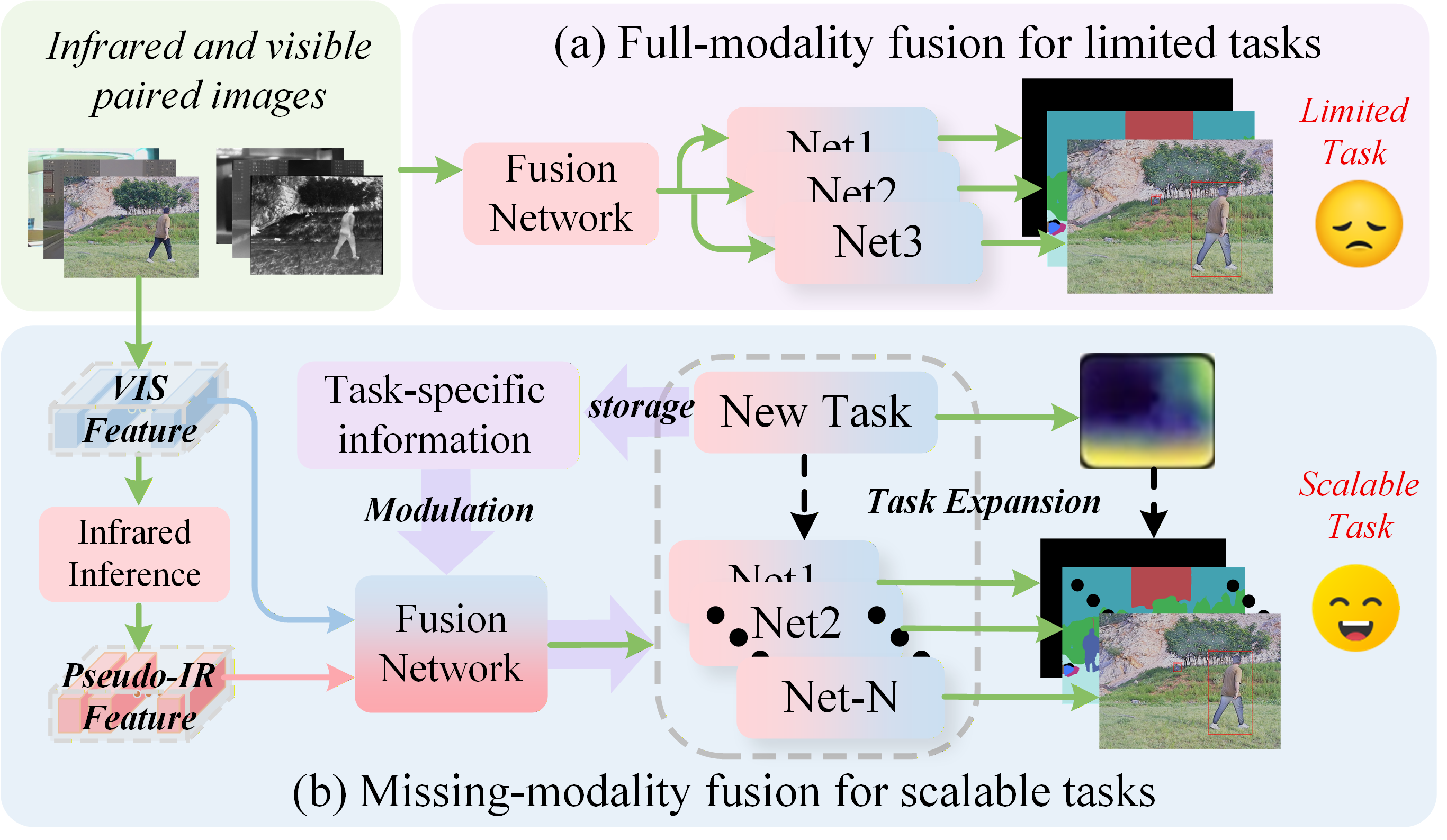}
	\caption{Comparison between (a) conventional full-modality fusion for predefined tasks  and (b) our visible-only fusion framework for scalable downstream-task adaptation.}
	\label{fig1}
\end{figure}

Notably, the goal of improving fusion image quality is to better support downstream visual tasks. Recently, task-driven image fusion methods, such as SeAFusion~\cite{43}, DetFusion~\cite{40}, and MRFS~\cite{44}, incorporate downstream tasks supervision during fusion network training for task-adaptive fusion results. IDF-TDDF~\cite{21} achieves multi-task adaptability through task-instruction fine-tuning, while CLDyN~\cite{7} constructs a multi-task closed-loop feedback mechanism to guide the fusion network in responding to different task requirements. Although these methods represent SOTA solutions for multi-task-oriented image fusion, both rely on cumulative joint training. When new tasks emerge in real-world scenarios, they need to revisit and jointly retrain all previously observed task data, resulting in increasing training time and data-retention requirements, while potentially degrading performance on previously learned tasks.

To address the above issues, we propose SDVIFusion, a visible-only infrared-visible image fusion framework for scalable downstream tasks. The proposed framework consists of two main components: Semantic Graph-guided Pseudo-infrared Fusion (SGPF) and Downstream-task Continual Fusion Adaptation (DCFA). Specifically, SGPF introduces a semantic-guided graph neural network, where semantic regions in the visible image are constructed as graph nodes. Through contextual information interaction among semantic nodes, SGPF infers the potential infrared information of different image regions and finally achieves  single-visible image fusion through feature interaction. This design enables infrared feature inference to go beyond the local appearance of individual regions by jointly considering semantic categories, spatial positions, and contextual relationships with surrounding instances. As a result, it can alleviate the problem that different semantic regions tend to be predicted with similar or even homogeneous thermal responses.

To make the fusion results adaptable to scalable downstream tasks, DCFA introduces a continual learning mechanism based on shared knowledge and task-specific preference. By learning differentiated task-related information, DCFA provides task-oriented fusion modulation for different task requirements. This mechanism effectively alleviates gradient conflicts during incremental task learning and enables the model to continuously adapt to newly introduced downstream tasks.

Compared with prior works, SDVIFusion exhibits two key advantages. First, it incorporates a semantic graph-guided mechanism that leverages semantic category, spatial location and contextual relationships to infer pseudo-infrared features. This strategy enhances the semantic consistency and regional diversity of inferred infrared features, thereby achieving superior fusion quality under single-visible input. Second, the proposed framework introduces a continual learning paradigm that jointly optimizes shared knowledge and task-specific preferences, enabling the fusion network to adaptively accommodate new downstream tasks.  Our work is the first to unify single-visible image fusion and incremental task adaptation within a single framework, thereby enhancing the practicality of fusion methods in real-world scenarios. The main contributions  are summarized as follows:

\begin{itemize}
	\item We introduce a semantic-guided graph neural network to infer region-differentiated latent thermal infrared information through contextual interaction among semantic regions, enabling visible-only generation of fused images with thermal saliency and structural details.
	
	\item We propose a continual fusion adaptation mechanism to adapt fusion results to scalable downstream vision tasks. By learning task-specific preferences from different tasks and introducing task-conditioned residual modulation, the fused images can be adapted to scalable downstream tasks without revisiting historical task data.
	
	\item Experimental results demonstrate that our method outperforms existing single-modality fusion methods. Moreover, during continual adaptation to incremental downstream tasks, it effectively maintains stable task performance with only negligible parameter growth.
\end{itemize}

\section{Related Work}
\subsection{Infrared-visible  Fusion under Missing Infrared}
Traditional infrared-visible image fusion methods based on CNN~\cite{33,34,35,49,50}, CNN-Transformer~\cite{26,27,28,45,46}, GAN~\cite{29, 30} or diffusion models~\cite{31, 32}  generally rely on paired infrared-visible images during training and inference. However, continuous infrared image acquisition is often hindered by practical deployment constraints. To tackle the absence of infrared modality, MagicFuse~\cite{2} mines intra-visible-spectrum structural knowledge through a diffusion model to achieve single visible image fusion. But the generative process easily cause unstable thermal responses and weak structural consistency. DCMIF~\cite{1} transfers and fuses visible-to-infrared clues in a dictionary coefficient domain. However, its representation ability is limited by the dictionary capacity, making it difficult to fully model instance-level semantic relationships and spatial contextual dependencies in complex scenes.

\begin{figure*}[t]
	\centering
	\includegraphics[width=0.95\textwidth]{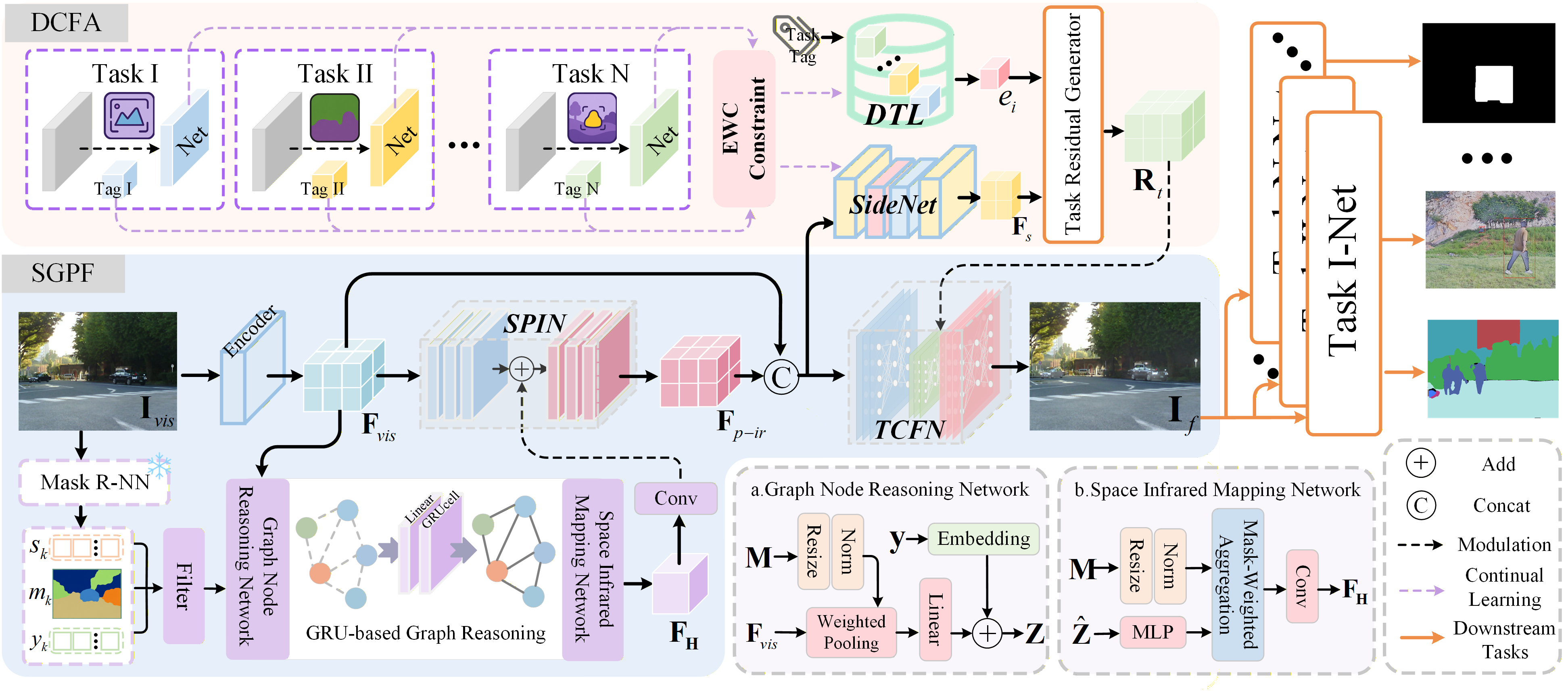}
	\caption{Overall architecture of the proposed SDVIFusion framework. SGPF infers infrared-related information from the visible image through graph-based semantic reasoning and generates the base fused image by integrating the visible and pseudo-infrared features. DCFA continually adapts SGPF to sequential downstream tasks through task-specific residual learning.}
	\label{fig2}
	
\end{figure*}

\subsection{Downstream Task-guided Image Fusion}
Visually appealing fused images do not necessarily lead to improved performance on downstream vision tasks, which has motivated the growing interest in task-guided image fusion~\cite{38, 39, 41, 42, 48} in recent years. MetaFusion~\cite{25}, TarDAL~\cite{11}, IRFS~\cite{24} introduce downstream task supervision into the training process of fusion networks, enabling the fused images to better adapt to specific downstream tasks. However, their reliance on task- or scene-specific supervision limits robustness and cross-scene generalization. To alleviate this problem, SAGE~\cite{22} and SpTFuse~\cite{37} injects generalizable semantic representations extracted by SAM~\cite{23} into the fusion framework to improve the adaptability of fusion results across different scenes. Nevertheless, the above methods are still not well suited for multi-task scenarios. IDF-TDDF~\cite{21} enables multi-task adaptation through task-instruction tuning, while CLDyN~\cite{7} uses a closed-loop feedback mechanism to guide the fusion network toward different task requirements. However, these methods all rely on cumulative joint training, making it difficult to efficiently accommodate continuously expanding task requirements and consequently limiting their adaptability and performance in real-world applications.

\section{Methodology}

As shown in Fig.~\ref{fig2}, SDVIFusion consists of two main components: SGPF and DCFA. The SGPF module is designed to infer pseudo-infrared features and generate a base fused image with only visible input. To achieve this, semantic instance regions are first extracted from the visible image and organized into an instance relation graph. The graph neural network is then used to model contextual interactions among semantic nodes, allowing the model to infer region-differentiated potential thermal infrared information. The inferred pseudo-infrared features are further fused with visible features to produce a base fused image. DCFA further injects task-specific requirements learned through continual learning into the fusion network, enabling the fused results to adapt to scalable downstream tasks.

\subsection{Semantic Graph-guided Pseudo-Infrared Fusion}
\label{subsec:sgpf}

Given a visible image $\mathbf {I}_{vis}$, SGPF first feeds it into a frozen pretrained instance segmentation model, i.e., Mask R-CNN, to obtain a set of instance regions:
\begin{equation}
	\mathbf{O} = \{o_1,o_2,\ldots,o_N\},
\end{equation}
where $N$ denotes the number of detected instances in the current image. The $k$-th instance is represented as $o_k = \{\bm m_k, y_k, s_k\}$, where $\bm m_k$ is the segmentation mask of the $k$-th instance, $y_k$ is its category label, and $s_k$ is the corresponding detection confidence. Subsequently, segmentation masks with confidence scores lower than a predefined threshold $T$ are discarded to reduce the influence of unreliable segmented regions on subsequent information extraction. The remaining masks $\mathbf{M}=\{\bm m_1, \bm m_2, \ldots, \bm m_n\}$ and their corresponding category labels $\mathbf{y}=\{y_1,y_2,\ldots,y_n\}$ are used for graph reasoning.

After that, each selected instance region is regarded as a graph node, while the spatial adjacency and semantic contextual relationships among instances are modeled as graph edges. Specifically, the visible image $\mathbf {I}_{vis}$ is first fed into the visible encoder composed of four residual convolutional blocks to obtain the visible feature $\mathbf{F}_{vis}$. As shown in Fig.\ref{fig2}(a), the instance masks $\mathbf{M}$, instance labels $\mathbf{y}$, and visible feature $\mathbf {F}_{vis}$ are fed into the Graph Node Reasoning Network (GNRN) to obtain the graph node matrix: 
\begin{equation}
	\mathbf{Z}=\operatorname{GNRN}(\mathbf{M},\mathbf{y},\mathbf{F}_{vis}),
\end{equation}
where $\mathbf{Z}=\{\mathbf{z}_k\}_{k=1}^{n}$ denotes the set of instance-level node features.

After obtaining the graph nodes of instance regions, we further construct the instance relation graph. Three types of relationships are jointly considered, including node feature similarity, spatial adjacency, and category consistency. The node feature similarity is used to measure 
the correlation between two regions:
\begin{equation}
	s_{i,j}^{\mathrm{feat}}
	=
	\operatorname{Softmax}
	\left(
	\frac{\mathbf{z}_{i}^{\top}\mathbf{z}_{j}}{\sqrt{d}}
	\right),
\end{equation}
where $d$ denotes the feature dimension of each graph node. The spatial adjacency is used to make graph reasoning consistent with the real scene structure:
\begin{equation}
	s^{\mathrm{spatial}}_{i,j}
	=
	\frac{
		|\bm m_i \cap \bm m_j|
	}{
		|\bm m_i \cup \bm m_j|+\epsilon
	},
\end{equation}
where $|\cdot|$ denotes the number of pixels contained in the corresponding region, $\bm m_i$ and $\bm m_j$ denote the $i$-th and $j$-th instance masks, respectively, and $\epsilon$ is a small constant introduced to avoid division by zero. The category consistency is used to inject explicit semantic priors:
\begin{equation}
	s_{i,j}^{\mathrm{label}}
	=
	\begin{cases}
		1, & y_i = y_j,\\
		0, & y_i \neq y_j.
	\end{cases}
\end{equation}
For each node pair $(i,j)$, we concatenate the feature similarity, spatial adjacency, and category consistency as the edge representation $\bm e_{i,j}=\left[s_{i,j}^{\mathrm{feat}},s_{i,j}^{\mathrm{spatial}},s_{i,j}^{\mathrm{label}}\right]$. A two-layer linear block is used to adaptively fuse edge representation into a unified edge weight, which measures the information propagation strength between two instance nodes:
\begin{equation}
	{a}_{i,j}=\operatorname{Sigmoid}\big(\operatorname{Linear}(\bm e_{i,j})\big).
	\label{eq:adj_weight}
\end{equation}
Accordingly, we construct a weighted instance-level semantic relation graph: $\mathcal{G}=(\mathbf{Z},\mathbf{A})$, where $\mathbf{A}=[a_{i, j}]_{n\times n}$ is the learned weighted adjacency matrix.

Based on the constructed semantic relation graph, we perform graph neural reasoning to propagate contextual information among instance nodes. This allows different semantic regions to perceive each other and infer more reasonable infrared priors according to the scene structure of each image. Specifically, we stack multiple graph reasoning layers. In each layer, node features are first linearly transformed, then aggregated according to the learned adjacency matrix $\mathbf{A}$. A GRU~\cite{36}-based gated update function  $\mathrm{GGR}(\cdot)$ is further adopted to adaptively fuse the aggregated contextual information with the current node state:
\begin{equation}
	\mathbf{Z}^{l+1}=\mathrm{GGR}(\mathbf{Z}^{l},\mathbf{A}),\quad l=0,\ldots,L-1.
	\label{eq:gnn}
\end{equation}
After $L$ graph reasoning layers, we obtain the updated node features $\hat{\mathbf{Z}}$ by graph reasoning.

As shown in Fig.\ref{fig2}(b), the updated node features $\hat{\mathbf{Z}}$ and the spatial mask $\mathbf{M}$ are then fed into the Space Infrared Mapping Network (SIMN), which maps instance-level semantic representations back to the spatial domain and generates the spatial thermal prior feature $\mathbf{F_H}$.

\begin{figure}[t]
	\centering
	\includegraphics[width=0.95\columnwidth]{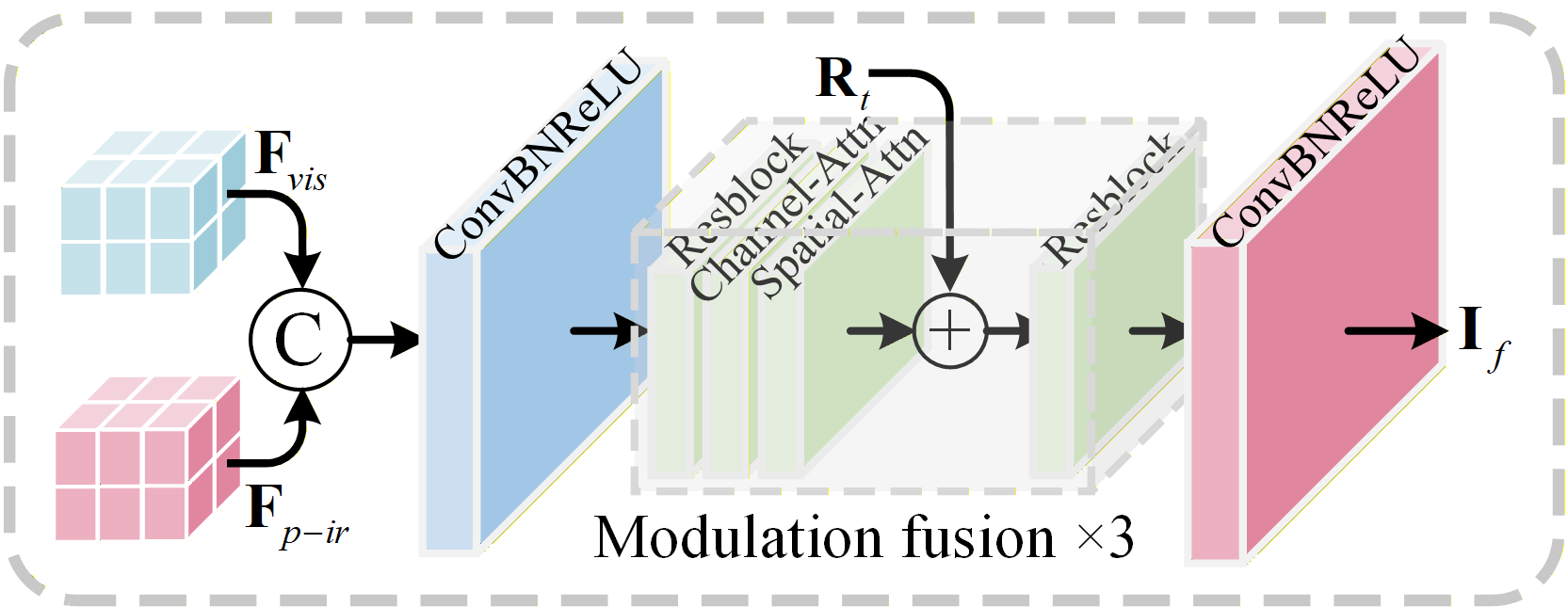}
	\caption{Architecture of the TCFN.}
	\label{fig3}
\end{figure}

Subsequently, the visible feature $\mathbf{F}_{vis}$ and the thermal prior  $\mathbf{F_H}$ are jointly fed into the Structured Pseudo-Infrared Inference Network (SPIN). SPIN uses the inferred infrared prior to structurally modulate the visible feature, producing pseudo-infrared features with compensated thermal information:
\begin{equation}
	\mathbf{F}_{p\text{-}{ir}}=\operatorname{SPIN}(\mathbf{F}_{vis}, \mathbf{F_H}).
	\label{eq:spin}
\end{equation}
Specifically, SPIN consists of two groups of deep convolutional blocks, where the infrared prior feature is introduced between them for feature modulation. Each deep convolutional block contains three residual convolutional units to further enhance the feature representation capability. The pseudo-infrared feature $\mathbf{F}_{p\text{-}{ir}}$ is then decoded by a lightweight reconstruction decoder consisting of two convolutional layers to obtain the pseudo-infrared image $\mathbf{I}_{p\text{-}{ir}}$.

With the pseudo-infrared feature containing thermal response cues, we further perform basic fusion. The visible feature and the pseudo-infrared feature are first concatenated along the channel dimension to get the concat feature $\mathbf{F}_{con}$. As shown in Fig.\ref{fig2}, $\mathbf{F}_{con}$ is fed into the Task Control Fusion Network (TCFN), which consists of multiple convolutional and attention-based modules. TCFN reconstructs a natural and clear fused image while integrating visible structural details and pseudo-infrared thermal cues:
\begin{equation}
	\mathbf{I}_f=\operatorname{TCFN}\big(\operatorname{Concat}(\mathbf{F}_{vis},\mathbf{F}_{p\text{-}{ir}})\big).
	\label{eq:base_fusion}
\end{equation}

During pseudo-infrared inference training, we jointly optimize pixel reconstruction, gradient structure, and total variation constraints to ensure data consistency, structural alignment, and spatial smoothness. The overall inference loss is formulated as
{\small
	\begin{equation}
		\begin{aligned}
			\ell_{\mathrm{inf}}
			={}&
			\underbrace{
				\left\|
				\mathbf{I}_{p\text{-}ir}
				-
				\mathbf{I}_{ir}
				\right\|_1
			}_{\ell_{\mathrm{rec}}}
			+
			\underbrace{
				\left\|
				\nabla\mathbf{I}_{p\text{-}ir}
				-
				\nabla\mathbf{I}_{vis}
				\right\|_1
			}_{\ell_{\mathrm{grad}}}
			\\
			&+
			\underbrace{
				\left\|
				\nabla_x\mathbf{I}_{p\text{-}ir}
				\right\|_1
				+
				\left\|
				\nabla_y\mathbf{I}_{p\text{-}ir}
				\right\|_1
			}_{\ell_{\mathrm{tv}}}.
		\end{aligned}
		\label{eq:pseudo_loss}
	\end{equation}
}

For basic fusion training, TCFN is optimized using intensity and gradient consistency constraints, enabling the fused image to preserve visible structures while enhancing thermal-salient information. The overall fusion loss is defined as
{\small
	\begin{equation}
		\begin{aligned}
			\ell_{\mathrm{fus}}
			={}&
			\underbrace{
				\left\|
				\mathbf{I}_f
				-
				\max
				\left(
				\mathbf{I}_{p\text{-}ir},
				\mathbf{I}_{vis}
				\right)
				\right\|_1
			}_{\substack{\ell_{\mathrm{int}}}}
			\\
			&+
			\underbrace{
				\left\|
				\nabla\mathbf{I}_f
				-
				\max
				\left(
				\nabla\mathbf{I}_{p\text{-}ir},
				\nabla\mathbf{I}_{vis}
				\right)
				\right\|_1
			}_{\substack{\ell_{\mathrm{fgrad}}}} .
		\end{aligned}
		\label{eq:fusion_loss}
	\end{equation}
}
The $\max(\cdot)$ operation encourages the fused image to inherit thermal-salient responses from the pseudo-infrared image and structural edge information from the visible image.

\subsection{Downstream-Task Continual Fusion Adaptation}

To preserve the quality of the basic fused image while providing task-specific guidance for scalable downstream tasks, we introduce a continual fusion adaptation mechanism that combines task-general modulation features with task-specific offset vectors. Based on the frozen basic fusion decoder TCFN, different levels of feature modulation are introduced to adapt the fused image to scalable downstream tasks. Specifically, we employ SideNet to learn a modulation basis shared across tasks, and design a Dynamic Task Library (DTL) to store task-specific offset vectors learned from different tasks.

SideNet is composed of two convolutional layers and one residual convolutional block and only takes the fused feature $\mathbf{F}_{con}$ as input. Therefore, it can extract a task-shared modulation basis that is generally useful for downstream tasks from the fused representation. In contrast, DTL stores task-offset pairs, which can be formulated as
\begin{equation}
	\mathcal{V}
	=
	\{(\mathcal{T}_{t}, \mathbf{e}_{t})\}_{t=1}^{T},
	\label{eq:dtl}
\end{equation}
where $\mathcal{T}_{t}$ denotes the $t$-th task label , $\mathbf{e}_{t}$ denotes the corresponding learnable task offset vector and $T$ denotes the number of learned tasks. Since DTL only receives the task label as input, its representation ability is constrained by task-level priors and is used to express the specific preference of the current task.

Given the fused feature $\mathbf{F}_{con}$, we first feed it into SideNet to obtain the shared modulation feature $\mathbf{F}_{s}$. Meanwhile, the task label $\mathcal{T}_{t}$ is used to retrieve the corresponding task offset vector $\mathbf{e}_{t}$ from DTL. Then, the shared modulation feature $\mathbf{F}_{s}$ and the task-specific offset vector $\mathbf{e}_{t}$ are jointly fed into the Task Residual Generator (TRG) to generate task-adaptive fusion modulation residuals:
\begin{equation}
	\mathbf{R}_{t}
	=
	\operatorname{TRG}(\mathbf{F}_{s}, \mathbf{e}_{t}),
	\label{eq:trg}
\end{equation}
where TRG consists of several convolution-based composite blocks. Finally, the generated task modulation residuals are injected into the frozen TCFN to perform task-oriented modulation, producing the task-adaptive fused image:
\begin{equation}
	\mathbf{I}_{adf}
	=
	\operatorname{TCFN}(\mathbf{F}_{con}, \mathbf{R}_{t}).
	\label{eq:adf}
\end{equation}
The resulting fused image is more suitable for the corresponding downstream task. It is then fed into a frozen downstream task network to obtain the task output $\mathbf{I}_{task}$.

To mitigate catastrophic forgetting during task-incremental learning, we apply Elastic Weight Consolidation (EWC) to constrain the SideNet and TRG parameters. Specifically, when learning the first task, the model is optimized normally without EWC regularization. After the training of the current task, the importance of each shared parameter is estimated and stored as the Fisher information matrix. For the $j$-th shared parameter $\theta_j$, its Fisher importance on task $\mathcal{T}_{t}$ is approximated by the averaged squared gradient:
\begin{equation}
	\textbf{F}_j^t
	=
	\frac{1}{K_t}
	\sum_{k=1}^{K_t}
	\left(
	\frac{\partial \ell_{\mathrm{task}}^t(\mathcal{B}_k)}
	{\partial \theta_j}
	\right)^2,
\end{equation}
where $\mathcal{B}_k$ denotes the $k$-th mini-batch sampled from the training dataset $\mathcal{D}_t$ of task $\mathcal{T}_t$, and $K_t$ is the number of mini-batches used for Fisher information estimation.  $\ell_{\mathrm{task}}^t$ denotes the loss associated with the $t$-th downstream task.

When learning subsequent tasks, the accumulated Fisher information is used to constrain the update of shared parameters. Parameters with low Fisher values remain flexible, whereas those with high values are strongly constrained to preserve previous knowledge. The Fisher information matrix has accumulated in the previous learning tasks as:
\begin{equation}
	\textbf{F}_j
	=
	\sum_{k=1}^{t-1} \textbf{F}_j^{k}.
	\label{eq:acc_fisher}
\end{equation}
The EWC regularization term is defined as
\begin{equation}
	\ell_{\mathrm{ewc}}
	=
	\sum_{j}
	\textbf{F}_j
	\left(
	\theta_j-\theta_j^{*}
	\right)^2 ,
	\label{eq:ewc}
\end{equation}
where $\theta_j$ denotes the current value of the $j$-th shared parameter, $\theta_j^{*}$ denotes the stored parameter value after learning previous tasks, and $\textbf{F}_j$ measures the accumulated importance of this parameter to previous tasks.

To preserve fusion quality during task adaptation, the fusion loss $\ell_{\mathrm{fus}}$ is still retained in the training process. Meanwhile, the downstream task loss $\ell_{\mathrm{task}}$ is introduced to modulate fused image toward the target task. Therefore, the overall optimization objective is formulated as
\begin{equation}
	\ell_{\mathrm{tcf}}
	=
	(\ell_{\mathrm{task}} +
	\ell_{\mathrm{ewc}})
	+ \lambda \ell_{\mathrm{fus}} .
	\label{eq:ocfa_loss}
\end{equation}
where $\lambda$ is a trade-off parameter that balances the basic fusion quality and downstream task adaptation.

\section{Experiment}

\subsection{Experimental Settings}

\textbf{Datasets.}
We randomly select visible-infrared image pairs to evaluate the fusion performance from FLIR dataset (train: 5445, test: 765) and MSRS dataset~\cite{10} (train: 536, test: 179). To evaluate the performance of our method on incremental downstream tasks, we further conduct experiments on M$^3$FD~\cite{11} (train: 1278, test: 238), FMB~\cite{12} (train: 608, test: 141), and VT5000~\cite{13} (train: 2417, test: 283) for object detection(Od), semantic segmentation(Seg), and salient object detection(Sod), respectively. All images are randomly cropped into $128 \times 128$ patches for training.

\textbf{Implementation Details.} Our model training proceeds in three phases: pseudo-infrared inference, basic fusion and task adaptation. All training stages are optimized using the Adam optimizer with a learning rate of $1\times10^{-4}$. The first two stages are trained for 100 epochs with a batch size of $48$. The third stage is trained for 20 epochs with a batch size of 2. The hyperparameter $\lambda$ in Eq.~(24) is set to 3, while the instance confidence threshold $T$ in the SGPF module is set to 0.5. The downstream task models used in our method are YOLOv5s, SegFormer~\cite{9}, and CTDNet~\cite{8}. All experiments are conducted on a single NVIDIA GeForce RTX 4090 GPU, and the model is implemented using PyTorch 1.8.1 with CUDA 11.1.

\begin{figure}[h]
	\centering
	\includegraphics[width=0.95\columnwidth]{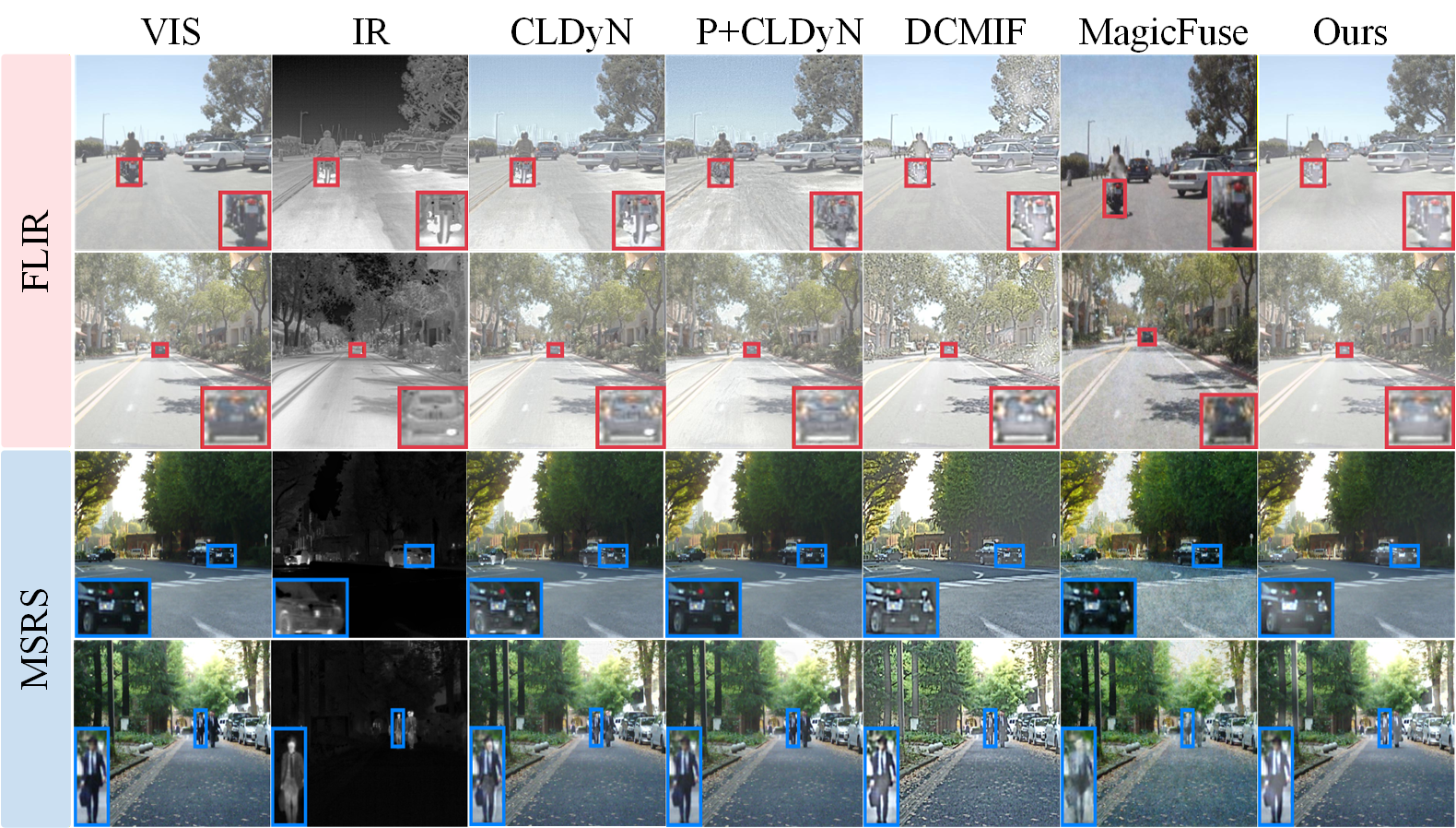}
	\caption{Qualitative comparison of different fusion methods on the FLIR and MSRS datasets.}
	\label{fig4}
\end{figure}

\newcommand{\best}[1]{\textbf{#1}}
\newcommand{\second}[1]{\underline{#1}}

\begin{table}[h]
	\centering
	
	\setlength{\tabcolsep}{2.6pt}
	\renewcommand{\arraystretch}{0.95}
	\scriptsize
	
	\resizebox{0.95\columnwidth}{!}{
		\begin{tabular}{cc|cc|ccc}
			\toprule
			\multirow{2}{*}{\textbf{Dataset}}
			& \multirow{2}{*}{\textbf{Metric}}
			& \multicolumn{1}{c}{\shortstack{\textbf{Full-modality}\\\textbf{Fusion}}}
			& \multicolumn{1}{c|}{\shortstack{\textbf{PID-based}\\\textbf{Fusion}}}
			& \multicolumn{3}{c}{\textbf{Missing-modality Fusion}} \\
			
			\cmidrule(lr){3-3}
			\cmidrule(lr){4-4}
			\cmidrule(lr){5-7}
			
			&
			& \textbf{CLDyN}
			& \textbf{P+CLDyN}
			& \textbf{DCMIF}
			& \textbf{MagicFuse}
			& \textbf{Ours} \\
			\midrule
			
			\multirow{6}{*}{\textbf{FLIR}}
			& PSNR$\uparrow$
			& \best{57.766}
			& 57.551
			& 57.058
			& 56.052
			& \second{57.731} \\
			
			& Qabf$\uparrow$
			& \best{0.613}
			& 0.405
			& 0.348
			& 0.138
			& \second{0.466} \\
			
			& Qcb$\uparrow$
			& \best{0.497}
			& 0.445
			& 0.435
			& 0.351
			& \second{0.468} \\
			
			& SSIM$\uparrow$
			& \best{1.374}
			& 1.228
			& 1.236
			& 0.768
			& \second{1.361} \\
			
			& VIF$\uparrow$
			& \second{0.387}
			& 0.314
			& 0.347
			& 0.266
			& \best{0.439} \\
			
			& QNCIE$\uparrow$
			& 0.808
			& 0.807
			& \second{0.811}
			& 0.805
			& \best{0.821} \\
			
			\midrule
			
			\multirow{6}{*}{\textbf{MSRS}}
			& PSNR$\uparrow$
			& \best{58.519}
			& 57.888
			& 57.216
			& 57.585
			& \second{58.227} \\
			
			& Qabf$\uparrow$
			& \best{0.722}
			& 0.621
			& 0.339
			& 0.426
			& \second{0.675} \\
			
			& Qcb$\uparrow$
			& \best{0.555}
			& 0.500
			& 0.454
			& 0.486
			& \second{0.515} \\
			
			& SSIM$\uparrow$
			& \best{1.258}
			& 1.181
			& 0.855
			& 1.066
			& \second{1.208} \\
			
			& VIF$\uparrow$
			& \best{0.467}
			& 0.391
			& 0.294
			& 0.394
			& \second{0.439} \\
			
			& QNCIE$\uparrow$
			& \second{0.818}
			& 0.808
			& 0.804
			& 0.810
			& \best{0.821} \\
			
			\bottomrule
		\end{tabular}
	}
	
	\caption{Quantitative comparison on the FLIR and MSRS datasets. 
		\best{Bold} and \second{underlined} values indicate the best and second-best results, respectively.}
	\label{tab1}
\end{table}

\begin{figure*}[t]
	\centering
	\includegraphics[width=0.95\textwidth]{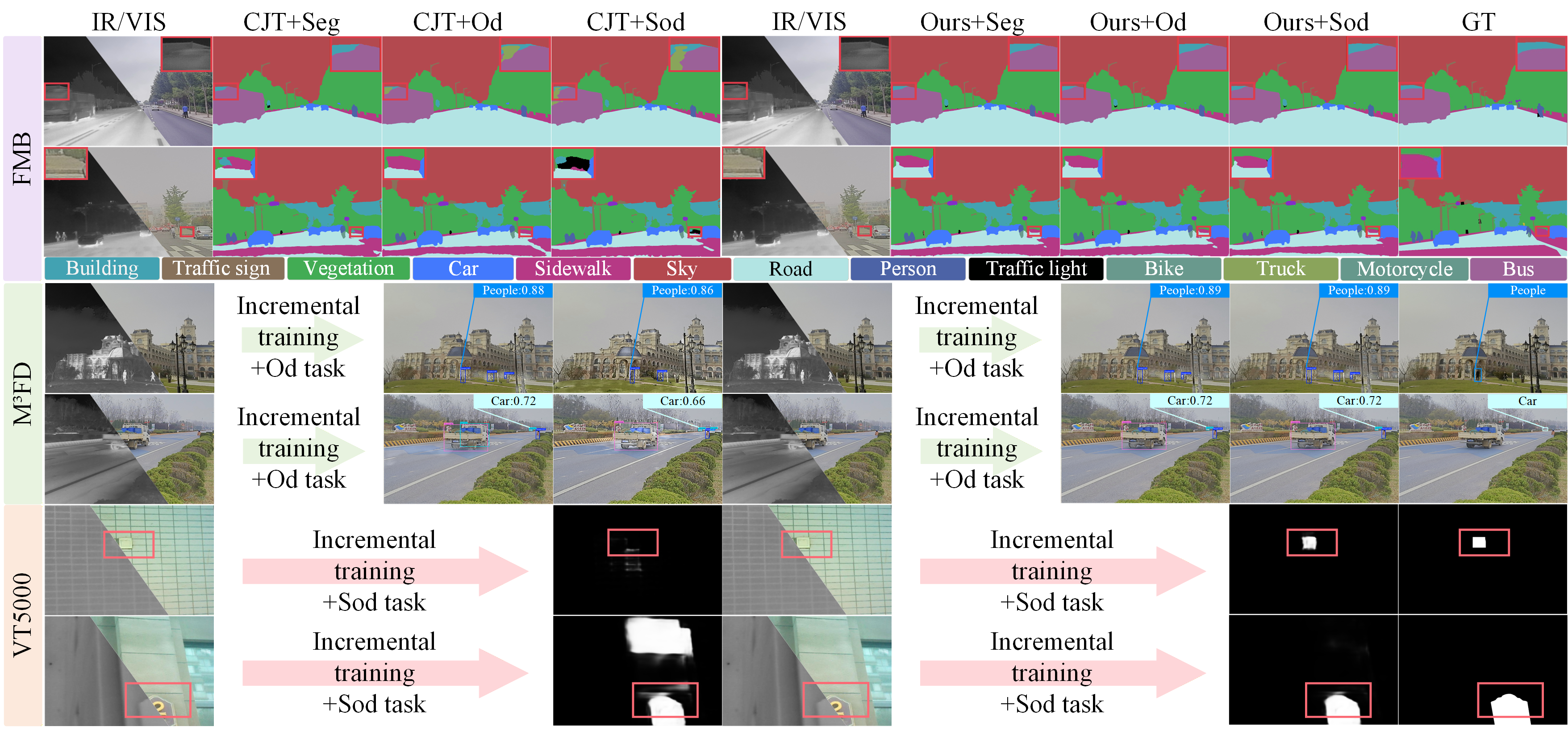}
	\caption{Qualitative comparison between CJT and our method under the incremental task order Seg$\rightarrow$OD$\rightarrow$SOD. The columns present the outputs after each task is sequentially introduced, while the arrow regions denote tasks that have not yet been learned.}
	\label{fig7}

\end{figure*}

\subsection{Fusion Performance Comparison}
To evaluate the fusion performance of our method, we compare it with representative full-modality and infrared-missing fusion methods. The main paper reports the results of CLDyN~\cite{7}, DCMIF~\cite{1}, and MagicFuse~\cite{2}, while the comparisons with TIMFusion~\cite{3}, CoCoNet~\cite{4}, DCEvo~\cite{5}, and OCCO~\cite{6} \textbf{are provided in the supplementary material due to space limitations}. Furthermore, PID~\cite{20} is used as the infrared generator and combined with full-modality fusion methods for additional comparison. For quantitative evaluation, we adopt six common metrics, including PSNR~\cite{17}, Qabf~\cite{14}, Qcb~\cite{15}, SSIM~\cite{16}, VIF~\cite{18}, and QNCIE~\cite{19}.

As shown in Table~\ref{tab1}, under the condition where the infrared modality is unavailable, our method significantly outperforms existing infrared-missing methods and the cascaded strategy that employs PID to generate infrared images prior to fusion. Notably, without relying on infrared data, the proposed method also achieves performance comparable to full-modality methods on multiple metrics. Fig~\ref{fig4} further presents the qualitative results. These results demonstrate that our method can effectively  preserves the structure and background texture of the original visible images while clearly enhancing the thermal information of salient targets without introducing obvious artifacts, thereby achieving a better balance between target saliency and structural preservation.

\begin{table}[t]
	\centering
	
	\setlength{\tabcolsep}{5.0pt}
	\renewcommand{\arraystretch}{0.8}
	\scriptsize
	
	\resizebox{0.9\columnwidth}{!}{
		\begin{tabular}{cc|cccc}
			\toprule
			\textbf{Tasks}
			& \textbf{Methods}
			& \textbf{mIoU}$\uparrow$
			& \textbf{mAP}$\uparrow$
			& \textbf{mFm}$\uparrow$
			& \textbf{mEm}$\uparrow$ \\
			\midrule
			
			--
			& Ref 
			& 64.812
			& 0.526
			& 0.711
			& 0.841 \\
			
			\midrule
			
			\multirow{2}{*}{+Seg}
			& Ours
			& \best{64.690}
			& --
			& --
			& -- \\
			
			& CJT
			& \second{63.346}
			& --
			& --
			& -- \\
			
			\midrule
			
			\multirow{2}{*}{+OD}
			& Ours
			& \best{64.810}
			& \best{0.527}
			& --
			& -- \\
			
			& CJT
			& \second{63.049}
			& \second{0.501}
			& --
			& -- \\
			
			\midrule
			
			\multirow{2}{*}{+SOD}
			& Ours
			& \best{64.790}
			& \best{0.515}
			& \best{0.706}
			& \best{0.838} \\
			
			& CJT
			& \second{62.166}
			& \second{0.493}
			& \second{0.679}
			& \second{0.811} \\
			
			\bottomrule
		\end{tabular}
	}
	
	\caption{Stage-wise comparison under the incremental task order Seg$\rightarrow$OD$\rightarrow$SOD. Ref denotes the task-wise reference performance, which is obtained by retraining each specific task on the fusion outputs of the SGPF module. \best{Bold} indicates the best result, and \second{underline} indicates the second best.}
	\label{tab2}

\end{table}

\begin{figure}[h]
	\centering
	\includegraphics[width=\columnwidth]{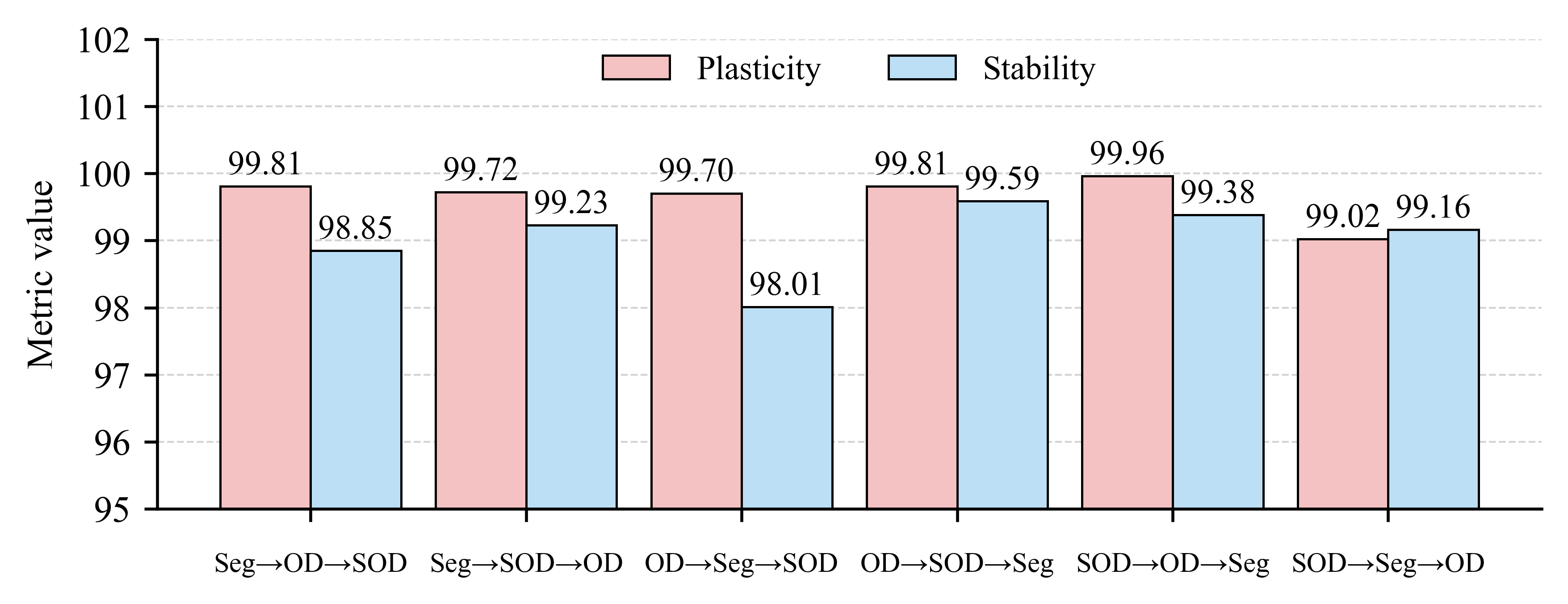}
	\caption{Plasticity and stability under different incremental task orders.}
	\label{fig5}
\end{figure}

\subsection{Adaptability Evaluation for Scalable Tasks}
To evaluate the continual downstream-task adaptation ability of our method, we adopt two normalized metrics, plasticity and stability\cite{47}. Since different downstream tasks use different evaluation metrics, we normalize the performance of each task by its corresponding reference performance, \textbf{with the detailed calculation provided in the supplementary material.} 

As shown in Fig.~\ref{fig5}, the proposed method maintains stable continual adaptation performance across different task orders. Plasticity remains close to 100\%, indicating effective learning of new tasks, while Stability also stays near 100\%, demonstrating strong preservation and occasional improvement of previously learned capabilities.

We experimentally compare our method with conventional cumulative joint training (CJT)~\cite{21, 7} under incremental downstream-task settings. For fairness, the SGPF-based fusion backbone is kept frozen, and only the SideNet branch inherited from our method is retained as the trainable adaptation component. When a new downstream task is introduced, CJT revisits all previously observed task datasets and jointly trains the shared SideNet parameters using the accumulated task set. As shown in Table~\ref{tab2} and Fig~\ref{fig7}, downstream-task performance gradually declines as the task sequence expands, indicating that repeatedly optimizing the same shared parameters for an increasing number of heterogeneous tasks weakens previously learned fusion preferences. In comparison, our method maintains stable performance throughout incremental task adaptation with negligible parameter growth, requiring only a 0.5 KB task-specific vector in the DTL for each newly introduced task.

\subsection{Ablation Study}

\begin{figure}[t]
	\centering
	\includegraphics[width=0.95\columnwidth]{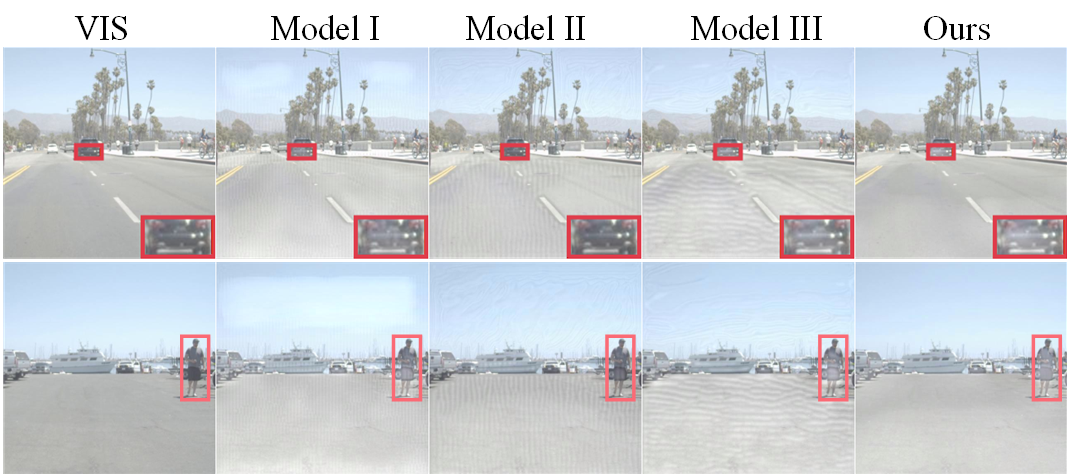}
	\caption{Qualitative comparison between SGPF and its ablated variants.}
	\label{fig6}

\end{figure}

\begin{table}[t]
	\centering
	
	\setlength{\tabcolsep}{2.2pt}
	\renewcommand{\arraystretch}{1}
	\scriptsize
	
	\resizebox{0.9\columnwidth}{!}{
		\begin{tabular}{c|cc|cccccc}
			\toprule
			\textbf{Methods}
			& \textbf{Prior}
			& \textbf{GNN}
			& \textbf{PSNR}$\uparrow$
			& \textbf{Qcbf}$\uparrow$
			& \textbf{Qcb}$\uparrow$
			& \textbf{SSIM}$\uparrow$
			& \textbf{VIF}$\uparrow$
			& \textbf{QNCIE}$\uparrow$ \\
			\midrule
			
			Model I
			& \xmark
			& \xmark
			& 57.664
			& 0.446
			& 0.441
			& 1.321
			& 0.414
			& 0.813 \\
			
			Model II
			& \cmark
			& \xmark
			& 57.663
			& 0.461
			& 0.464
			& 1.336
			& 0.425
			& 0.817 \\
			
			Model III
			& \xmark
			& \cmark
			& 57.723
			& 0.455
			& 0.459
			& 1.335
			& 0.424
			& 0.819 \\
			
			\textbf{SGPF}
			& \cmark
			& \cmark
			& \best{57.731}
			& \best{0.466}
			& \best{0.468}
			& \best{1.361}
			& \best{0.439}
			& \best{0.821} \\
			
			\bottomrule
		\end{tabular}
	}
	
	\caption{Quantitative comparison between SGPF and its ablated variants. The best result is highlighted in \best{bold}.}
	\label{tab4}

\end{table}

In this section, we evaluate the core components of SGPF and DCFA. The core of SGPF lies in semantic graph neural network-guided infrared prior modulation. To verify the contribution of each operation in this module to the fusion performance, we conduct ablation experiments on the FLIR dataset. The results are shown in Table~\ref{tab4}. Model I serves as the baseline, where infrared prior inference is removed and only SPIN and TCFN are retained for visible-only fusion. 

\textbf{Effectiveness of Prior and GNN.}
Based on Model I, Model II introduces instance-level spatial priors extracted by Mask R-CNN to better locate potentially infrared-salient regions and provide more targeted thermal compensation. Model III further employs graph reasoning to model contextual relationships among image regions and infer latent infrared information from visible features. As shown in Fig.~\ref{fig6}, both designs enhance infrared-like responses in salient targets and distant structures. The quantitative results in Table~\ref{tab4} also show consistent improvements over Model I, confirming their effectiveness in improving fusion quality.

\begin{table}[t]
	\centering
	
	\setlength{\tabcolsep}{2.1pt}
	\renewcommand{\arraystretch}{1.05}
	\scriptsize
	
	\resizebox{0.9\columnwidth}{!}{
		\begin{tabular}{c|c|cc|cccc}
			\toprule
			\multirow{2.5}{*}{\textbf{Methods}}
			& \multicolumn{1}{c|}{\textbf{SGPF}}
			& \multicolumn{2}{c|}{\textbf{DCFA}}
			& \multirow{2.5}{*}{\textbf{mIoU}$\uparrow$}
			& \multirow{2.5}{*}{\textbf{mFm}$\uparrow$}
			& \multirow{2.5}{*}{\textbf{mEm}$\uparrow$}
			& \multirow{2.5}{*}{\textbf{mAP$_{50\text{-}95}$}$\uparrow$} \\
			\cmidrule(lr){2-2}
			\cmidrule(lr){3-4}
			& \textbf{GNN+Prior}
			& \textbf{DTL}
			& $\boldsymbol{\ell}_{\mathrm{ewc}}$
			& & & & \\
			\midrule
			
			Model IV
			& \cmark
			& \xmark
			& \xmark
			& 62.793
			& 0.674
			& 0.811
			& 0.497 \\
			
			Model V
			& \cmark
			& \cmark
			& \xmark
			& 63.440
			& 0.678
			& 0.817
			& 0.507 \\
			
			Model VI
			& \cmark
			& \xmark
			& \cmark
			& 63.228
			& 0.681
			& 0.819
			& 0.503 \\
			
			\midrule
			
			Model VII
			& \xmark
			& \cmark
			& \cmark
			& 62.517 
			& 0.671
			& 0.808
			& 0.489 \\
			
			\textbf{SDVIFusion}
			& \cmark
			& \cmark
			& \cmark
			& \best{64.790}
			& \best{0.706}
			& \best{0.838}
			& \best{0.515} \\
			
			\bottomrule
		\end{tabular}
	}
	\caption{Quantitative comparison of the joint ablation variants of SGPF and DCFA under the training order of Seg$\rightarrow$OD$\rightarrow$SOD. The best result is highlighted in \best{bold}.}
	\label{tab3}

\end{table}

As shown in Fig.~\ref{fig6}, by jointly integrating the spatial prior and GNN, the complete SGPF produces clearer small targets and thin structures, more stable thermal compensation, and better preservation of visible textures, achieving the best results across all metrics. We further evaluate the contributions of DCFA and its coordination with SGPF in Table~\ref{tab3}.

\textbf{Effectiveness of DTL and $\ell_{\mathrm{ewc}}$.}
Based on Model IV, Models V and VI introduce DTL and $\ell_{\mathrm{ewc}}$, respectively. DTL stores learnable task-specific offset vectors to provide differentiated fusion preferences for different downstream tasks, while $\ell_{\mathrm{ewc}}$ constrains important shared adaptation parameters to reduce interference among sequential tasks. Compared with Model IV, both variants achieve consistent improvements in mIoU, mFm, mEm, and mAP$_{50\text{-}95}$. These results demonstrate that task-specific preference modeling and shared-knowledge preservation are both essential for effective continual fusion adaptation.

\textbf{Coordination between SGPF and DCFA.}
To further evaluate whether the semantic graph-guided pseudo-infrared representation generated by SGPF benefits subsequent task adaptation, Model VII removes the GNN-based semantic reasoning and instance-level prior guidance while retaining the complete DCFA. Compared with Model VII, SDVIFusion achieves consistently better performance on all downstream-task metrics, demonstrating that SGPF establishes a semantically discriminative fusion representation containing potential thermal cues, while DCFA exploits this representation to perform task-specific continual adaptation. 

\section{Conclusion}

In this paper, we propose SDVIFusion, a lightweight visible-only infrared-visible fusion framework for missing infrared modality and scalable downstream tasks in real-world scenarios. SDVIFusion uses semantic graph reasoning to infer region-aware pseudo-infrared features, enabling visible-only image fusion without real infrared inputs. Meanwhile, we introduce a continual fusion adaptation mechanism that generates task-adaptive residuals, enabling fused images to adapt to different downstream task requirements. Experimental results demonstrate that SDVIFusion achieves favorable fusion quality on multiple datasets, while demonstrating the adaptability to incremental downstream tasks.

\section*{Acknowledgments}
This work was supported in part by the National Natural Science Foundation of China (62571222, 62276120, 62161015), the Yunnan Fundamental Research Projects 202501AS070123, and the Major Science and Technology Special Projects of Yunnan Province 202502AD080006.

\bibliography{aaai2027}

% \input{ReproducibilityChecklist.tex}

% ==========================================
% Supplementary Materials
% ==========================================

\twocolumn[
\begin{center}
	\normalfont\rmfamily
	
	{\Large\bfseries
		Supplementary Materials for ``SDVIFusion: Visible-Only
		Infrared-Visible Image Fusion for Scalable Downstream Tasks''
		\par}
	
	\vspace{1.2em}
	
	{\normalsize
		Meng Ma\textsuperscript{\rm 1},
		Yafei Zhang\textsuperscript{\rm 1},
		Huafeng Li\textsuperscript{\rm 1},
		Wen Wang\textsuperscript{\rm 2},
		Pu Li\textsuperscript{\rm 1},
		Minghong Xie\textsuperscript{\rm 1,*}
		\par}
	
	{\normalsize
		\textsuperscript{\rm 1}School of Information Engineering and Automation,
		Kunming University of Science and Technology, Kunming, China\\
		\textsuperscript{\rm 2}School of Mathematics and Statistics,
		Yunnan University, Kunming, China
		\par}
	
	{\normalsize
		haruki\_ma@163.com,
		zyfeimail@163.com,
		hfchina99@163.com,
		sophia\_84@126.com,
		lip@stu.kust.edu.cn,
		minghongxie@163.com
		\par}
	
\end{center}
\vspace{1em}
]

\subsection{More Details of Our Method}

We present the learning procedure of SGPF in Algorithm.\ref{alg1}. It first extracts semantic instances from visible images and performs graph reasoning to model their contextual relationships. The refined node features are mapped into spatial thermal priors and used to generate pseudo-infrared features. After the pseudo-infrared inference branch is optimized using $\ell_{\mathrm{inf}}$ and frozen, the visible and pseudo-infrared features are concatenated and fed into TCFN, which is trained with $\ell_{\mathrm{fus}}$ to generate the base fused image.

\renewcommand{\algorithmicrequire}{\textbf{Input:}}
\renewcommand{\algorithmicensure}{\textbf{Output:}}

\makeatletter
\renewcommand{\fnum@algorithm}{\textbf{\fname@algorithm~\thealgorithm}}
\makeatother

\begin{algorithm}[h]
	\caption{The learning procedure of SGPF}
	\label{alg1}
	\begin{algorithmic}[1]
		\REQUIRE
		Paired visible-infrared training image
		$\{(\mathbf{I}_{vis},\mathbf{I}_{ir})\}$,
		frozen Mask R-CNN $\mathcal{N}_{seg}$,
		initialized SGPF modules
		
		\ENSURE
		Trained SGPF,
		pseudo-infrared image $\mathbf{I}_{p\text{-}ir}$,
		and fused image $\mathbf{I}_{f}$
		
		\STATE \textbf{Phase I: Pseudo-infrared inference}
		
		\FOR{$epoch=1$ to $E_{\mathrm{inf}}$}
		
		\STATE
		$(\mathbf{M},\mathbf{y})
		=\mathrm{Filter}
		\big(\mathcal{N}_{seg}(\mathbf{I}_{vis})\big)$
		
		\STATE
		$\mathbf{F}_{vis}
		=\mathrm{Encoder}(\mathbf{I}_{vis})$
		
		\STATE
		$\mathbf{Z}
		=\mathrm{GNRN}(\mathbf{M},\mathbf{y},\mathbf{F}_{vis})$
		
		\STATE
		$\mathbf{A}
		=\mathrm{GraphBuild}(\mathbf{Z},\mathbf{M},\mathbf{y})$
		
		\STATE
		$\widehat{\mathbf{Z}}
		=\mathrm{GGR}(\mathbf{Z},\mathbf{A})$
		
		\STATE
		$\mathbf{F}_{H}
		=\mathrm{SIMN}(\widehat{\mathbf{Z}},\mathbf{M})$
		
		\STATE
		$\mathbf{F}_{p\text{-}ir}
		=\mathrm{SPIN}(\mathbf{F}_{vis},\mathbf{F}_{H})$
		
		\STATE
		$\mathbf{I}_{p\text{-}ir}
		=\mathrm{Dec}_{ir}(\mathbf{F}_{p\text{-}ir})$
		
		\STATE
		Update the pseudo-infrared inference branch
		by minimizing $\ell_{\mathrm{inf}}$
		
		\ENDFOR
		
		\STATE Freeze the pseudo-infrared inference branch
		
		\STATE \textbf{Phase II: Base fusion}
		
		\FOR{$epoch=1$ to $E_{\mathrm{fus}}$}
		
		\STATE
		$\mathbf{F}_{con}
		=\mathrm{Concat}
		(\mathbf{F}_{vis},\mathbf{F}_{p\text{-}ir})$
		
		\STATE
		$\mathbf{I}_{f}
		=\mathrm{TCFN}(\mathbf{F}_{con})$
		
		\STATE
		Update TCFN by minimizing $\ell_{\mathrm{fus}}$
		
		\ENDFOR
		
		\STATE Return the trained SGPF and $\mathbf{I}_{f}$
		
	\end{algorithmic}
\end{algorithm}

Algorithm~\ref{alg2} presents the continual adaptation procedure of DCFA. For each newly introduced task, a task-specific offset is added to DTL and combined with the shared SideNet feature to generate task-adaptive residuals. SideNet, TRG, and the current task offset are optimized using the task, fusion, and EWC losses. After each task, the Fisher information and shared parameters are stored to reduce forgetting in subsequent tasks.

\begin{algorithm}[h]
	\caption{The learning procedure of DCFA}
	\label{alg2}
	\begin{algorithmic}[1]
		\REQUIRE 
		A sequence of tasks $\{\mathcal{T}_{i}\}_{i=1}^{T}$ with dataset $\{\mathcal{D}_{i}\}_{i=1}^{T}$, The initialized model $\mathcal{A}_0=\{\mathrm{SideNet}, \mathrm{DTL}, \mathrm{TRG}\}$, The frozen fusion model $\mathrm{TCFN}$ and downstream task model $\{\mathcal{N}_{i}\}_{i=1}^{T}$, Concat feature $\mathbf{F}_\mathrm{con}$
		\ENSURE 
		The adapted model $\mathcal{A}_T$ that generalizes across tasks$\{\mathcal{T}_{i}\}_{i=1}^{T}$, Task-adaptive fusion image $\mathbf{I}_\mathrm{adf}$, Downstream task output image $\mathbf{I}_\mathrm{task}$
		
		\FOR{$i=1$ to $T$}
		\IF{task $\mathcal{T}_{i}$ is new}
		\STATE Add task offset $\mathbf{e}_{i}$ into DTL
		\ENDIF
		
		\FOR{$epoch=1$ to $E$}
		
		\STATE $\mathbf{F}_{s}
		=\mathrm{SideNet}(\mathbf{F}_{\mathrm{con}})$, $\mathbf{e}_{i}
		=\mathrm{DTL}(\mathcal{T}_{i})$
		
		\STATE $\mathcal{R}_{t}
		=\mathrm{TRG}(\mathbf{F}_{s},\mathbf{e}_{i})$
		
		\STATE $\mathbf{I}_{\mathrm{adf}}
		=\mathrm{TCFN}(\mathbf{F}_{\mathrm{con}},\mathcal{R}_{i})$
		
		\STATE $\mathbf{I}_{\mathrm{task}} = \mathcal{N}_{i}(\mathbf{I}_{\mathrm{adf}})$
		
		\STATE $\ell_{\mathrm{tcf}}
		=
		\left(
		\ell_{\mathrm{task}}
		+
		\ell_{\mathrm{ewc}}
		\right)
		+
		\lambda \ell_{\mathrm{fus}}$
		
		\STATE Update SideNet, TRG, and $\mathbf{e}_{i}$ by minimizing $\ell_{\mathrm{tcf}}$
		\ENDFOR
		
		\STATE Estimate Fisher information on $\mathcal{D}_{\mathrm{i}}$, Accumulate Fisher information $\mathbf{F}$, Store current parameters as $\theta^{*}$, Save adapter checkpoint for task $\mathcal{T}_{i}$
		\ENDFOR
		
		\STATE Return the final adapted adapter $\mathcal{A}_{T}$
	\end{algorithmic}
\end{algorithm}

\begin{figure*}[t]
	\centering
	\includegraphics[width=\textwidth]{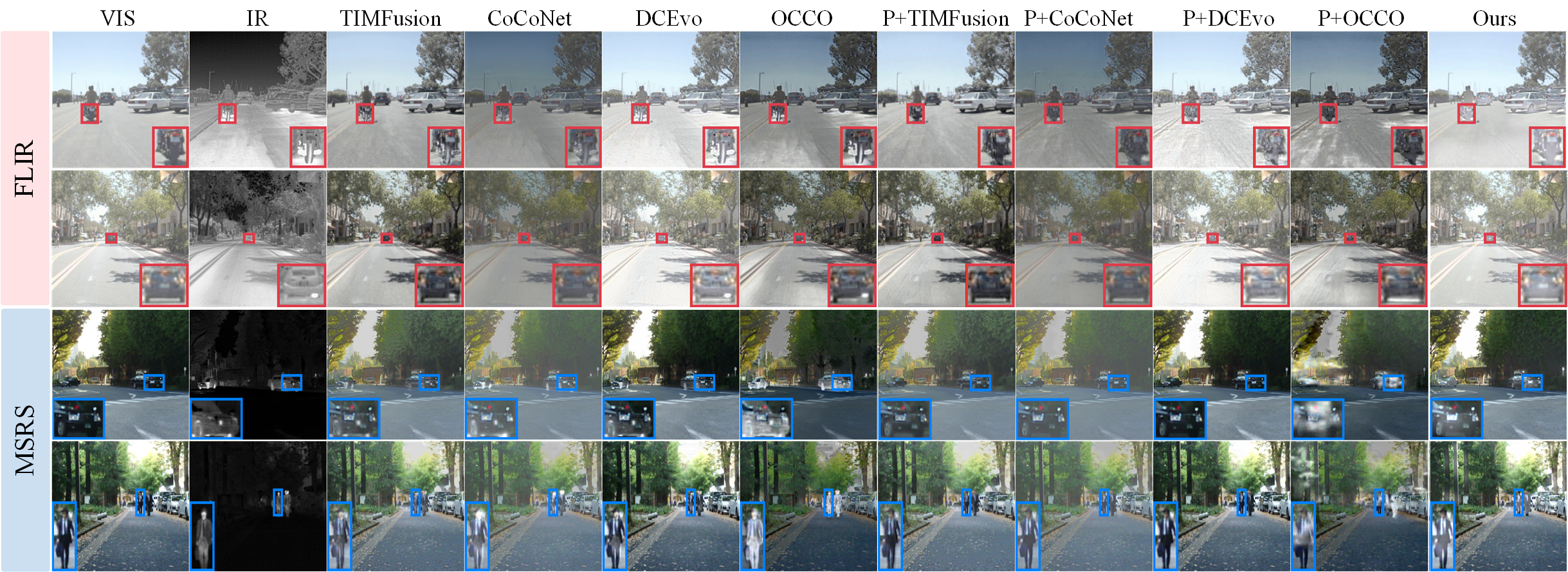}
	\caption{Additional qualitative comparison of different fusion methods on the FLIR and MSRS datasets. ``P+'' denotes the cascaded strategy that first generates a pseudo-infrared image using PID and then performs fusion with the corresponding method.}
	\label{fig8}
\end{figure*}

\subsection{More experimental results}
Fig.~\ref{fig8} presents additional qualitative comparisons that are omitted from the main paper due to space limitations. The conventional full-modality methods generally preserve visible structures but exhibit different degrees of target weakening, contrast distortion, or color degradation. When combined with PID-generated pseudo-infrared images, their fusion results are further affected by inaccurate thermal estimation, leading to blurred targets and occasional artifacts. In contrast, our method directly infers region-aware infrared information from visible images and produces clearer target responses while preserving background textures and natural scene appearance. The enlarged regions further demonstrate that our method achieves a better balance between infrared saliency enhancement and visible-detail preservation.

\begin{table}[!t]
	\centering
	
	\setlength{\tabcolsep}{3.5pt}
	\renewcommand{\arraystretch}{1.08}
	\scriptsize
	
	\resizebox{\columnwidth}{!}{
		\begin{tabular}{llcccc}
			\toprule
			\textbf{Task Order}
			& \textbf{Added Task}
			& \textbf{mIoU}$\uparrow$
			& \textbf{mF$_m$}$\uparrow$
			& \textbf{mE$_m$}$\uparrow$
			& \textbf{mAP$_{50\text{-}95}$}$\uparrow$ \\
			\midrule
			
			\multicolumn{2}{c}{Visible-only}
			& 62.851
			& 0.691
			& 0.816
			& 0.509 \\
			\midrule
			
			\multicolumn{2}{c}{Ref}
			& 64.812
			& 0.711
			& 0.841
			& 0.526 \\
			\midrule
			
			\multirow{3}{*}{SEG$\rightarrow$SOD$\rightarrow$OD}
			& +SEG
			& 64.690
			& --
			& --
			& -- \\
			
			& +SOD
			& 64.640
			& 0.707
			& 0.838
			& -- \\
			
			& +OD
			& 64.690
			& 0.710
			& 0.840
			& 0.525 \\
			\midrule
			
			\multirow{3}{*}{OD$\rightarrow$SEG$\rightarrow$SOD}
			& +OD
			& --
			& --
			& --
			& 0.525 \\
			
			& +SEG
			& 64.730
			& --
			& --
			& 0.527 \\
			
			& +SOD
			& 64.750
			& 0.704
			& 0.836
			& 0.505 \\
			\midrule
			
			\multirow{3}{*}{OD$\rightarrow$SOD$\rightarrow$SEG}
			& +OD
			& --
			& --
			& --
			& 0.525 \\
			
			& +SOD
			& --
			& 0.709
			& 0.839
			& 0.520 \\
			
			& +SEG
			& 64.770
			& 0.714
			& 0.843
			& 0.523 \\
			\midrule
			
			\multirow{3}{*}{SOD$\rightarrow$OD$\rightarrow$SEG}
			& +SOD
			& --
			& 0.708
			& 0.839
			& -- \\
			
			& +OD
			& --
			& 0.711
			& 0.840
			& 0.517 \\
			
			& +SEG
			& 64.830
			& 0.710
			& 0.841
			& 0.521 \\
			\midrule
			
			\multirow{3}{*}{SOD$\rightarrow$SEG$\rightarrow$OD}
			& +SOD
			& --
			& 0.708
			& 0.839
			& -- \\
			
			& +SEG
			& 64.700
			& 0.710
			& 0.840
			& -- \\
			
			& +OD
			& 64.820
			& 0.711
			& 0.841
			& 0.519 \\
			
			\bottomrule
		\end{tabular}
	}
	\caption{Stage-wise downstream-task performance under five incremental task orders. Visible-only denotes the results obtained by directly feeding visible images into downstream tasks. The results under the SEG$\rightarrow$OD$\rightarrow$SOD training order have already been reported in the main paper and are therefore omitted here. ``--'' indicates that the corresponding task has not yet been introduced.}
	\label{tab5}
\end{table}

Table~\ref{tab5} presents the downstream-task performance of our method under different incremental training orders, together with the results obtained using visible images alone. Compared with the visible-only baseline, our method achieves improved performance by leveraging the complementary information provided by infrared images. Moreover, our method maintains stable downstream-task performance across different incremental training orders. As new tasks are sequentially introduced, previously learned tasks exhibit only minor performance fluctuations, with no substantial degradation. These results demonstrate that the proposed continual adaptation mechanism effectively mitigates inter-task interference while preserving previously acquired capabilities throughout task-incremental learning.

\textbf{Adaptability Evaluation for Scalable Tasks.} To evaluate the continual downstream-task adaptation ability of our method, we adopt two normalized metrics, plasticity and stability. Since different downstream tasks use different evaluation metrics, we first normalize the performance of each task by its corresponding reference performance. Specifically, let $P_{t,i}$ denote the performance on the $i$-th task after learning the $t$-th task, and let $P_i^{\mathrm{ref}}$ denote the reference performance of the $i$-th task. The normalized performance is defined as
\begin{equation}
	\hat{P}_{t,i}
	=
	\frac{P_{t,i}}{P_i^{\mathrm{ref}}}.
\end{equation}
Plasticity measures the ability of the model to learn newly introduced tasks, which is defined as
\begin{equation}
	\mathrm{Plasticity}
	=
	\frac{1}{T}
	\sum_{i=1}^{T}
	\hat{P}_{t,i}.
\end{equation}
Stability measures the ability of the model to preserve previously learned task knowledge after learning new tasks. It is defined as one minus the normalized forgetting:
\begin{equation}
	\mathrm{Stability}
	=
	1
	-
	\frac{1}{T-1}
	\sum_{i=1}^{T-1}
	\frac{
		\max_{i \leq t < T}\hat{P}_{t,i}
		-
		\hat{P}_{T,i}
	}{
		\max_{i \leq t < T}\hat{P}_{t,i}
	}.
\end{equation}
A higher plasticity value indicates better adaptation to newly introduced tasks, while a higher stability value indicates less forgetting of previously learned tasks.

\begin{table}[h]
	\centering
	\setlength{\tabcolsep}{3.2pt}
	\renewcommand{\arraystretch}{1.08}
	\scriptsize
	
	\resizebox{\columnwidth}{!}{
		\begin{tabular}{lcccccc}
			\toprule
			\textbf{Task Order}
			& \textbf{PSNR}$\uparrow$
			& \textbf{Q$_{abf}$}$\uparrow$
			& \textbf{Q$_{cb}$}$\uparrow$
			& \textbf{SSIM}$\uparrow$
			& \textbf{VIF}$\uparrow$
			& \textbf{Q$_{\mathrm{NCIE}}$}$\uparrow$ \\
			\midrule
			
			Base Fusion
			& 59.053
			& 0.742
			& 0.477
			& 1.347
			& 0.484
			& 0.819 \\
			
			OD$\rightarrow$SEG$\rightarrow$SOD
			& 59.206
			& 0.745
			& 0.488
			& 1.351
			& 0.497
			& 0.820 \\
			
			OD$\rightarrow$SOD$\rightarrow$SEG
			& 59.144
			& 0.745
			& 0.484
			& 1.349
			& 0.489
			& 0.821 \\
			
			SEG$\rightarrow$OD$\rightarrow$SOD
			& 58.861
			& 0.737
			& 0.467
			& 1.342
			& 0.476
			& 0.815 \\
			
			SEG$\rightarrow$SOD$\rightarrow$OD
			& 59.061
			& 0.742
			& 0.478
			& 1.347
			& 0.486
			& 0.819 \\
			
			SOD$\rightarrow$OD$\rightarrow$SEG
			& 59.098
			& 0.744
			& 0.480
			& 1.348
			& 0.485
			& 0.820 \\
			
			SOD$\rightarrow$SEG$\rightarrow$OD
			& 59.096
			& 0.743
			& 0.477
			& 1.348
			& 0.484
			& 0.818 \\
			
			\bottomrule
		\end{tabular}
	}
	\caption{Fusion-quality comparison on FMB after continual adaptation under six different task orders. Base Fusion denotes the basic fused images generated by SGPF before downstream-task adaptation. All results are evaluated after completing the corresponding task sequence.}
	\label{tab6}
\end{table}

\textbf{The fusion quality after incrementation.} To evaluate whether continual downstream-task adaptation compromises the intrinsic fusion quality, we further assess the fused images on FMB after completing six different incremental task orders. As shown in Table~\ref{tab6}, the fusion metrics obtained under all task orders remain close to those of the base fusion model. Although minor fluctuations are observed under different task sequences, no substantial degradation occurs in the overall fusion quality. These results indicate that the frozen fusion backbone and retained fusion constraint enable DCFA to adapt the fused images to sequential downstream tasks while effectively preserving their basic visual quality.

\begin{figure}[h]
	\centering
	\includegraphics[width=\columnwidth]{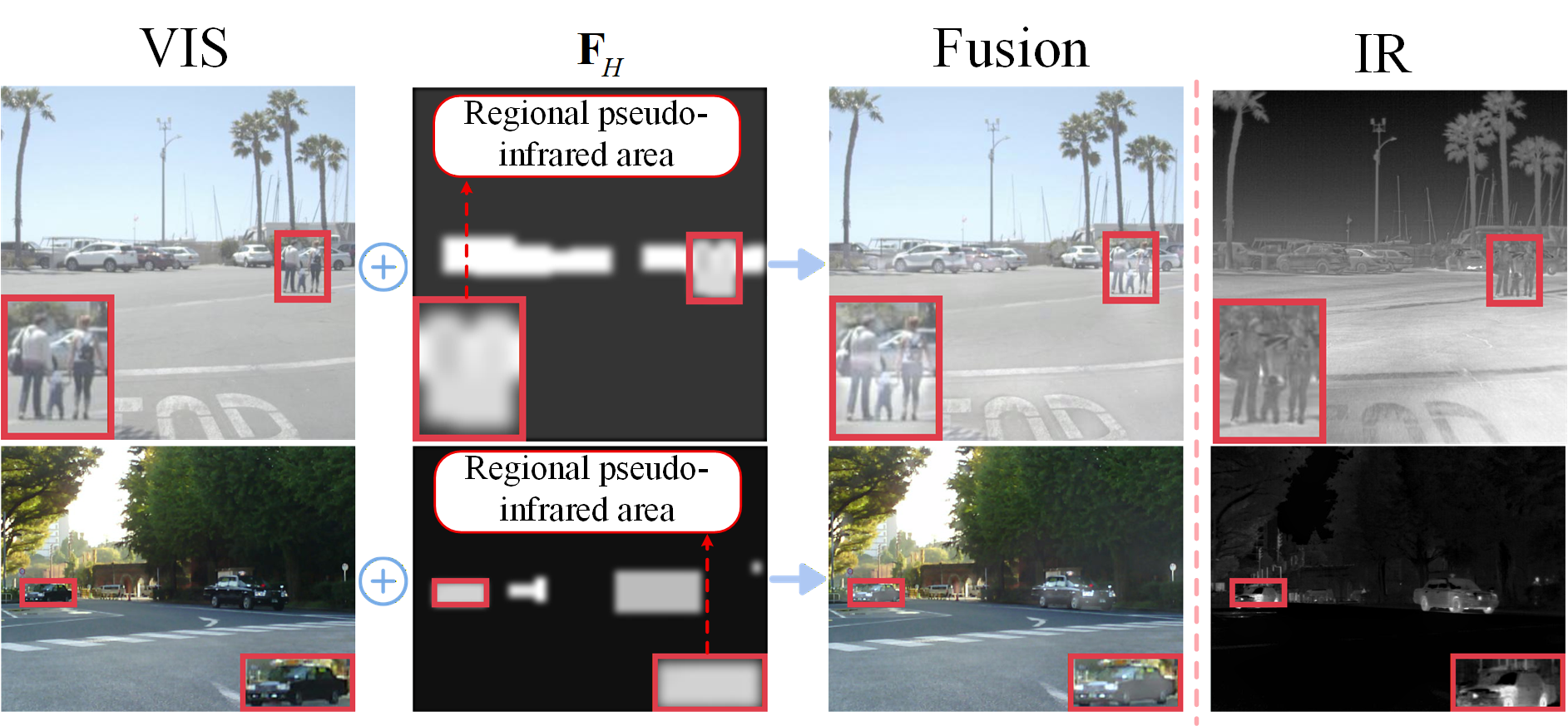}
	\caption{Visualization of the inferred spatial thermal prior $\mathbf{F_H}$ and the corresponding fusion results. The red boxes highlight regions where $\mathbf{F_H}$ successfully captures  infrared-salient responses, enabling the fused image to enhance thermal targets while preserving visible structural details.}
	\label{fig9}
\end{figure}

\textbf{Visualization of Inferred Infrared Priors:} To further verify whether the semantic graph neural network can infer effective latent infrared information from visible images, we visualize the spatial infrared prior feature $\mathbf{F_H}$. As shown in the Fig.~\ref{fig9}, without relying on real infrared inputs, the proposed method can infer infrared prior features with salient regional responses using only visible images. It can be observed that the high-response regions in $\mathbf{F_H}$ are spatially consistent with the thermally salient regions in the real infrared images, indicating that semantic graph reasoning can effectively capture latent infrared perception cues. Guided by this prior, the model can generate fused images with clear infrared target responses, thereby improving the target saliency and scene perception capability of visible-only fusion results.

\begin{table}[h]
	\centering
	
	\setlength{\tabcolsep}{4.2pt}
	\renewcommand{\arraystretch}{1.00}
	\scriptsize
	\begin{tabular}{c|c|cc|c|c}
		\toprule
		\multirow{2}{*}{\textbf{$\lambda$}}
		& \textbf{Seg}
		& \multicolumn{2}{c|}{\textbf{SOD}}
		& \textbf{OD}
		& \multirow{2}{*}{\textbf{Retention}(\%)$\uparrow$} \\
		\cmidrule(lr){2-2} \cmidrule(lr){3-4} \cmidrule(lr){5-5}
		& mIoU$\uparrow$
		& meanFm$\uparrow$
		& meanEm$\uparrow$
		& mAP$_{50\text{-}95}\uparrow$
		& \\
		\midrule
		1
		& 63.97 & 0.690 & 0.828 & 0.494 & 97.01 \\
		2
		& 64.69 & 0.690 & 0.827 & 0.508 & 97.93 \\
		3
		& \best{64.79} & \best{0.706} & \best{0.838} & \best{0.515} & \best{99.19} \\
		4
		& 64.68 & 0.689 & 0.825 & 0.509 & 97.88 \\
		5
		& 64.31 & 0.694 & 0.829 & 0.506 & 97.89 \\
		\bottomrule
	\end{tabular}
	
	\caption{Influence of parameter $\lambda$ in downstream-task continual fusion adaptation. The performance retention is computed using the base fusion results as reference under the training order of  Seg$\rightarrow$OD$\rightarrow$SOD.}
	\label{tab7}
\end{table}

\textbf{Influence of Parameter $\lambda$:} To evaluate the influence of the loss parameter $\lambda$ in OCFA training on model performance, we conduct comparative experiments with different $\lambda$ values. As shown in Table\ref{tab7}, when $\lambda$ is increased from 1 to 3, the downstream-task performance of the model gradually improves. However, when $\lambda$ is further increased from 3 to 5, the model performance shows an obvious decline. Therefore, we set the loss parameter $\lambda$ to 3 in our experiments to achieve the best overall performance.

\begin{table}[t]
	\centering
	\setlength{\tabcolsep}{4pt}
	\renewcommand{\arraystretch}{1.05}
	\small
	\begin{tabular}{c|cccccc}
		\toprule
		$T$
		& PSNR$\uparrow$
		& $Q_{abf}\uparrow$
		& $Q_{cb}\uparrow$
		& SSIM$\uparrow$
		& VIF$\uparrow$
		& $Q_{NCIE}\uparrow$ \\
		\midrule
		0.3 & 57.034 & 0.428 & 0.435 & 1.317 & 0.421 & 0.811 \\
		0.4 & 57.498 & 0.431 & 0.441 & 1.334 & 0.424 & 0.813 \\
		0.5 & \best{57.731} & \best{0.466} & \best{0.468}
		& \best{1.361} & \best{0.439} & \best{0.821} \\
		0.6 & \second{57.621} & \second{0.459} & \second{0.451}
		& \second{1.353} & \second{0.435} & \second{0.817} \\
		0.7 & 57.514 & 0.451 & 0.452 & 1.349 & 0.429 & 0.816 \\
		\bottomrule
	\end{tabular}
	\caption{Influence of the Instance Confidence Threshold $T$ in fusion performance.}
	\label{tab8}
\end{table}

\textbf{Influence of the Instance Confidence Threshold $T$.} To investigate the influence of the instance confidence threshold $T$ on fusion performance, we conduct experiments with different threshold values ranging from 0.3 to 0.7. As described in the SGPF module, this threshold determines whether detected instance regions are retained for subsequent semantic graph construction. As shown in Table~\ref{tab8}, the performance of all six evaluation metrics reaches its optimum when $T=0.5$. A lower threshold may introduce unreliable instance regions, thereby interfering with semantic relationship modeling and infrared prior inference. Conversely, an excessively high threshold may discard informative instances, limiting the contextual reasoning capability of the graph network. By setting $T=0.5$, the proposed method achieves a favorable balance between instance reliability and semantic information preservation, resulting in the best overall fusion performance. Therefore, we adopt $T=0.5$ in all experiments.

\begin{table}[h]
	\centering
	
	\setlength{\tabcolsep}{4pt}
	\renewcommand{\arraystretch}{1.1}
	
	\resizebox{\columnwidth}{!}{
		\begin{tabular}{lcccc}
			\toprule
			\textbf{Methods}
			& \textbf{Params (M)}$\downarrow$
			& \textbf{FLOPs (G)}$\downarrow$
			& \textbf{PSNR}$\uparrow$
			& \textbf{SSIM}$\uparrow$ \\
			\midrule
			DCMIF     
			& 7743.100 
			& 542.001  
			& \underline{57.058} 
			& \underline{1.236} \\
			
			MagicFuse 
			& 560.474  
			& 9263.000 
			& 56.052 
			& 0.768 \\
			
			SGPF      
			& \textbf{56.686} 
			& \textbf{189.568} 
			& \textbf{57.731} 
			& \textbf{1.361} \\
			
			SDVIFusion      
			& \underline{59.525} 
			& \underline{201.075} 
			& -- 
			& -- \\
			\bottomrule
		\end{tabular}
	}
	
	\caption{Comparison of model complexity and fusion performance. 
		Lower Params and FLOPs indicate better efficiency, while higher PSNR and SSIM indicate better performance. The FLOPs for each model are calculated using input images of size 256 × 256.}
	\label{tab9}
\end{table}

\subsection{Complexity Analysis}
As shown in Table~\ref{tab9}, SGPF achieves a favorable balance between model efficiency and fusion performance, reducing the parameter count by 99.27\% and 89.89\% compared with DCMIF and MagicFuse, respectively. Its computational cost is also reduced by 65.02\% compared with DCMIF and 97.95\% compared with MagicFuse. The number of parameters for both SGPF and SDVIFusion includes 44.401M parameters of the Mask R-CNN module used in the online inference process. Despite its substantially lower complexity, SGPF achieves the best PSNR and SSIM results, demonstrating that the proposed semantic graph reasoning mechanism can effectively infer infrared-related information with a lightweight architecture. After introducing DCFA, the complete SDVIFusion model increases the parameter count and FLOPs by only 5.01\% and 6.07\% over SGPF, respectively. Moreover, each newly introduced task requires only a 0.5 KB task-specific vector in the DTL, enabling stable incremental adaptation with negligible memory growth. This indicates that downstream-task continual adaptation introduces only limited additional computational and parameter overhead.

\subsection{Limitations}
Although the proposed method alleviates the homogeneous thermal responses commonly observed in existing pseudo-infrared inference methods and improves downstream-task adaptability, it cannot fully replace real infrared images in practical applications. In extreme conditions, such as very low illumination and adverse weather, visible images contain limited scene information, making it difficult to accurately infer latent infrared cues. In future work, we will incorporate stronger prior knowledge and constraint mechanisms to improve missing-infrared inference and enhance the reliability and robustness of missing-modality image fusion in complex scenes.

\end{document}